\documentclass[letterpaper]{article}
\usepackage[preprint]{aaai2027}
\usepackage[hyphens]{url}
\usepackage{graphicx}
\usepackage{natbib}
\usepackage{caption}
\usepackage{amsmath}
\usepackage{booktabs}
\usepackage{multirow}
\usepackage{pifont}
\newcommand{\cmark}{\ding{51}}
\newcommand{\xmark}{\ding{55}}
\newcommand{\ours}{CoWM-Forecast}
\title{CoWM-Forecast: A Collaborative Occupancy World Model for \\ Dynamic 4D Scene Forecasting}
\author{
    Jingliang He\textsuperscript{\rm 1, 2}\equalcontrib, 
    Xiongwei Zhao\textsuperscript{\rm 3, 4}\equalcontrib, 
    Hanye Li\textsuperscript{\rm 2, 3}, 
    Jinwen Xie\textsuperscript{\rm 3}, 
    Zihao Zhang\textsuperscript{\rm 2},  \\
    Baiyu Pan\textsuperscript{\rm 4},
    Yiming Ma\textsuperscript{\rm 3}, 
    Yanqun Tang\textsuperscript{\rm 1}\corresponding, 
    Xu Zhu\textsuperscript{\rm 2, 3}\corresponding
}
\affiliations{
    \textsuperscript{\rm 1}Sun Yat-sen University\\
    \textsuperscript{\rm 2}Shenzhen Loop Area Institute\\
    \textsuperscript{\rm 3}Harbin Institute of Technology\\
    \textsuperscript{\rm 4}UBTech Robotics Corp.\\
    hejliang5@mail2.sysu.edu.cn, tangyq8@mail.sysu.edu.cn, xuzhu@ieee.org

}

\begin{document}

\maketitle

\begin{abstract}
Occupancy world models (OWMs) forecast future 3D semantic occupancy grids over time by propagating latent states from an ego vehicle's observation history. However, ego-only forecasting is fundamentally observation-bounded: occluded or out-of-range scene elements cannot be reliably predicted even when they are visible to neighboring connected automated vehicles (CAVs). To address this gap, we propose CoWM-Forecast, a collaborative occupancy world model for communication-constrained 4D occupancy forecasting. CoTokenizer compresses dense semantic occupancy grids into discrete bird's-eye-view (BEV) token maps using a codebook shared across CAVs, enabling neighboring CAVs to transmit only compact token indices. CoFormer then performs collaborative latent forecasting through a Cross-Agent Context (CAC) Encoder and a Spatio-Temporal Propagation (STP) Decoder. The CAC Encoder aggregates pose-aligned current token representations from neighboring CAVs, while the STP Decoder leverages current and historical collaborative evidence to forecast future ego-centric occupancy states. Experiments on Co3SOP and CoHFF show that CoWM-Forecast consistently outperforms both single-vehicle world models and the multi-vehicle forecasting baseline given ground-truth future ego trajectories. Compared with the state-of-the-art occupancy forecasting baseline, CoWM-Forecast achieves relative improvements of 9.17\% and 12.52\% in semantic mean intersection over union (mIoU) averaged across the 1-, 2-, and 3-second forecasting horizons on Co3SOP and CoHFF, respectively. At the 3-second horizon, the corresponding relative improvements are 9.86\% and 13.72\%, respectively.
\end{abstract}

\begin{links}
    \link{Code}{https://github.com/hejliang5/CoWM-Forecast}
\end{links}

\section{Introduction} 
Reliable autonomous driving requires not only understanding the current environment but also anticipating how it will evolve. Semantic occupancy is well suited to this objective because it represents geometry, semantics, occupied space, and free space in a unified voxel-level representation~\cite{behley2019semantickitti,roldao2020lmscnet,yan2021sparse,huang2023tri,tian2023occ3d}. Occupancy world models (OWMs) further extend this representation into the temporal domain by forecasting future 3D occupancy states~\cite{zheng2024occworld,liao2025i2,gu2024dome,shi2026come}. However, existing OWMs are predominantly ego-only: their forecasts are bounded by what the ego vehicle has observed within its field of view in current or earlier frames. Consequently, they cannot reliably predict an occluded or out-of-range object that has never been visible to the ego vehicle, even when that object is already observed by a neighboring connected automated vehicle (CAV).
\begin{figure}[t]
  \centering
  \includegraphics[width=0.95\linewidth]{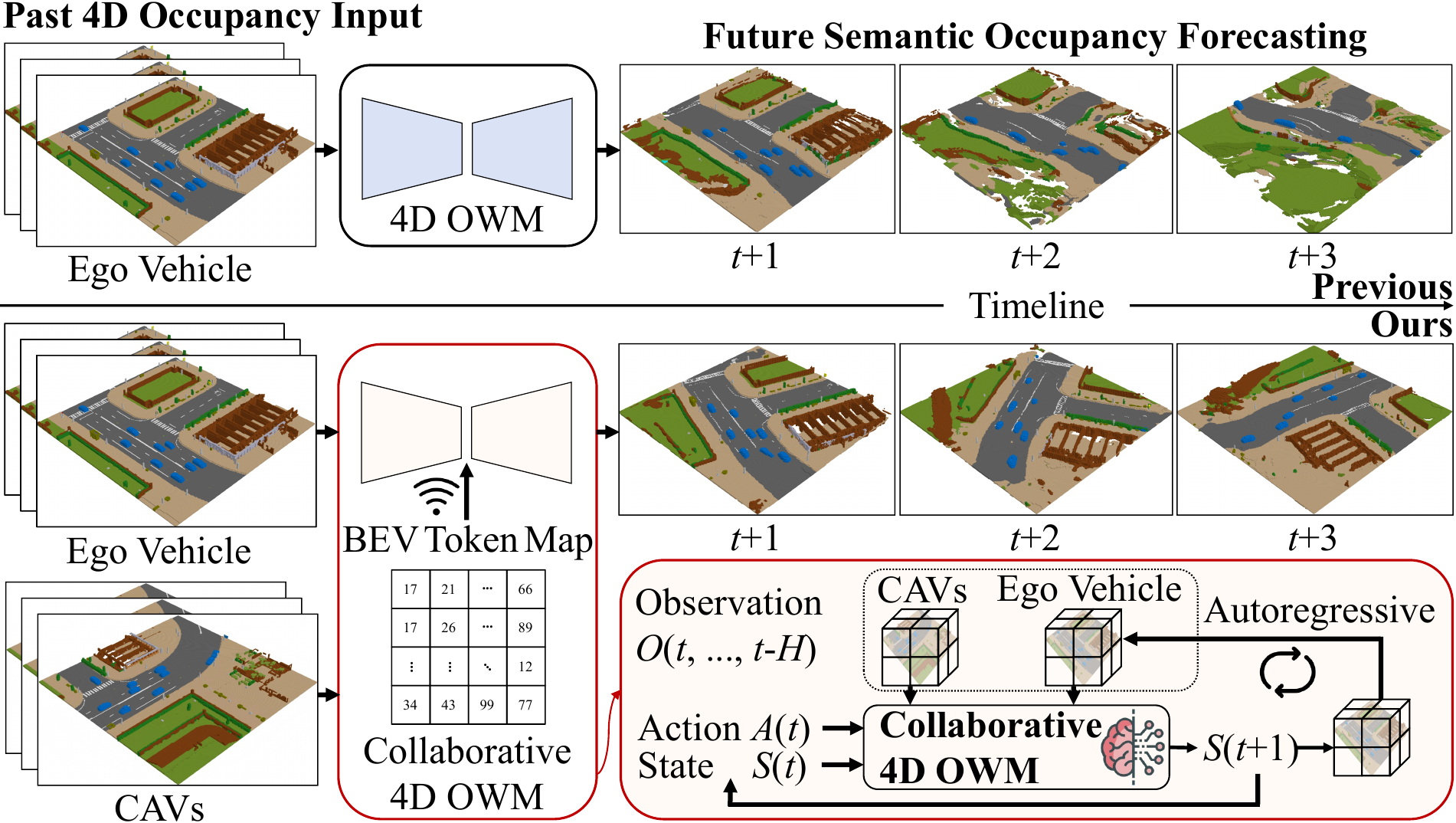}
  \caption{Comparison with previous ego-only OWMs. Existing methods mainly forecast future occupancy grids from an ego vehicle's own observations, whereas \ours\ constructs a collaborative 4D OWM that integrates observations from neighboring connected automated vehicles. }
  \label{tech_diff}
\end{figure}
Collaboration offers a natural way to overcome this observation boundary. Existing collaborative occupancy methods show that complementary multi-vehicle observations can recover occluded regions and enlarge the observable range~\cite{song2024collaborative,wu2025synthetic,chen2026vision,li2026sparse}. Nevertheless, these methods mainly improve current-scene perception. Recent cooperative systems have begun to explore future scene prediction~\cite{zhang2026multi,chen2026zercp}, but collaborative 4D semantic occupancy forecasting remains underexplored. In particular, it requires a world model that can incorporate both current and historical observations from neighboring CAVs into future ego-centric scene evolution under practical communication constraints.

Collaborative occupancy forecasting poses three key challenges. First, under communication bandwidth constraints, CAVs must compress dense 3D occupancy grids while preserving the spatial and semantic information needed for forecasting. Second, differences in coordinate frames, partial overlap between fields of view, and uncertainty in observations of moving objects complicate current-frame fusion. Third, long-horizon forecasting requires the model to align historical observations from neighboring CAVs with future ego frames and propagate the aligned features jointly with the ego vehicle's temporal memory.

To address these challenges, we propose \ours, a collaborative occupancy world model for 4D semantic occupancy forecasting, as illustrated in Fig.~\ref{tech_diff}. CoTokenizer addresses the communication challenge by compressing dense semantic occupancy grids into compact discrete BEV token maps using a codebook shared across CAVs. Each neighboring CAV therefore transmits compact token indices rather than a dense voxel grid, while the ego vehicle can reconstruct a structured semantic representation for collaborative forecasting. CoFormer then addresses collaborative spatio-temporal modeling through two complementary components. Its Cross-Agent Context (CAC) Encoder aggregates reliable, pose-aligned latent observations to construct a current ego-centric collaborative state. Its Spatio-Temporal Propagation (STP) Decoder transforms historical neighboring latent observations into future-aligned evidence and fuses them with ego temporal memory to forecast future BEV token maps. These maps are decoded into future semantic occupancy grids by a pretrained occupancy head.

Our contributions are summarized as follows:
\begin{itemize}
  \item We formulate and study communication-constrained collaborative 4D semantic occupancy forecasting, extending occupancy world modeling beyond the ego vehicle's observation history to complementary current and historical observations from neighboring CAVs.

  \item We propose \ours, which combines a discrete BEV token communication interface with collaborative spatio-temporal forecasting. CoTokenizer reduces the cost of transmitting dense occupancy, while CoFormer's CAC Encoder and the STP Decoder respectively address pose-aware current-scene aggregation and future-aligned propagation of multi-vehicle histories.

  \item Experiments on Co3SOP and CoHFF demonstrate consistent improvements over single-vehicle occupancy world models and the multi-vehicle baseline given ground-truth future ego trajectories. Compared with the state-of-the-art occupancy forecasting baseline, \ours\ achieves relative improvements of 9.17\% and 12.52\% in semantic mIoU averaged across the 1-, 2-, and 3-second forecasting horizons on Co3SOP and CoHFF, respectively. At the 3-second horizon, the corresponding relative improvements are 9.86\% and 13.72\%, respectively.
\end{itemize}

\begin{figure*}[t]
    \centerline{\includegraphics[width=\linewidth]{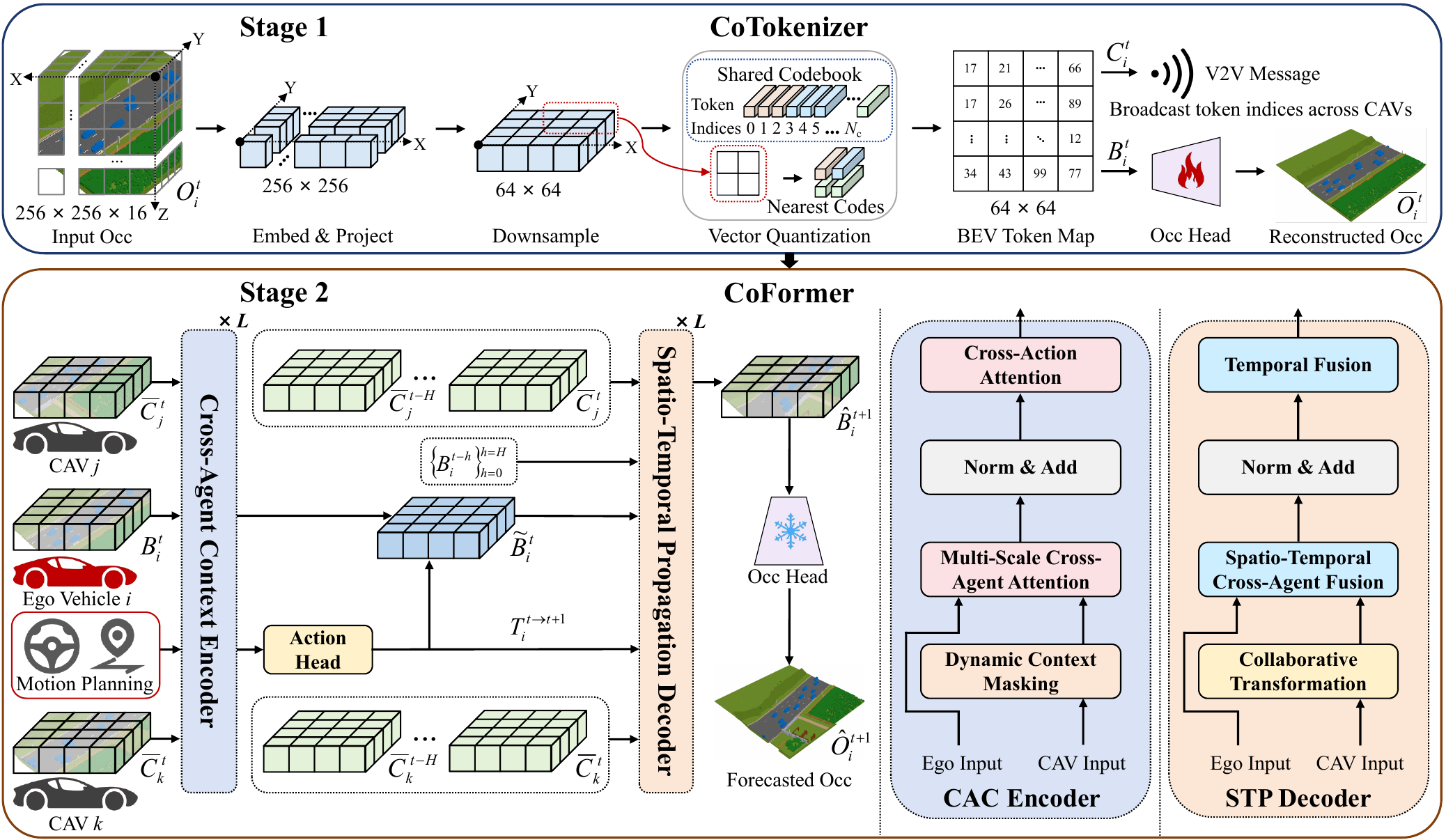}}
	 \caption{Overall pipeline of \ours. The model is trained in two stages. In Stage 1, CoTokenizer compresses dense 3D semantic occupancy grids into compact BEV token maps, assigns each token an index, and enables neighboring CAVs to broadcast token indices to the ego vehicle. In Stage 2, CoFormer performs latent-space propagation by fusing current and historical latent observations from both the ego vehicle and neighboring CAVs to forecast future BEV token maps, which are decoded into future occupancy grids by the pretrained Occ Head. Occ denotes occupancy.}
	 \label{fig:overall_pipeline}
\end{figure*}

\section{Related Work} 
\subsection{Occupancy Perception}
Semantic scene completion established 3D occupancy perception by recovering geometry and semantics from partial observations, as demonstrated by LiDAR-based methods~\cite{song2017semantic,roldao2020lmscnet,yan2021sparse,tian2023occ3d,TripleMixer}. Camera-based methods~\cite{cao2022monoscene,li2023voxformer,huang2023tri,wei2023surroundocc,zhang2023occformer,li2025occmamba} further advance single-vehicle semantic occupancy prediction. Collaborative approaches~\cite{chang2023bev,song2024collaborative,wu2025synthetic,chen2026vision,li2026sparse} recover occluded regions and expand the observable range by sharing complementary observations. Extending these benefits to future 3D scene prediction requires jointly modeling cross-agent context and temporal dynamics.

\subsection{Occupancy World Models}
Occupancy world models forecast future 3D scenes beyond current perception. Autoregressive methods~\cite{zheng2024occworld,wei2024occllama,liao2025i2,liao2025stcocc,yang2025driving,yan2025renderworld,xu2025occ,yang2026geniedrive,jin2026occtens} compress occupancy grids into latent tokens and roll out future states, while diffusion methods~\cite{gu2024dome,li2025uniscene,bian2025dynamiccity,wang2026occsora,shi2026come} emphasize generative fidelity and controllability. These predominantly single-vehicle models remain limited by ego observations. Multi-vehicle world models are still rare: ZeRCP~\cite{chen2026zercp} adopts a BEV semantic representation for cooperative scene prediction, whereas Multi-Agent~\cite{zhang2026multi} addresses transmission latency in remote driving with role-specialized agents and sparse mask-guided reconditioning. Our method advances this emerging direction by combining cross-agent observations with autoregressive latent modeling for collaborative semantic occupancy forecasting.

\section{Method}
\label{sec:method}
We study collaborative occupancy forecasting in a multi-vehicle driving scenario. At each time step, the ego vehicle observes its own occupancy state and receives compact messages from neighboring CAVs. The goal is to forecast future semantic occupancy grids over a fixed ego-centric region while satisfying a communication budget.

\subsection{Problem Formulation}
The communication topology is represented by an undirected graph $\mathcal{G}=(\mathcal{N},\mathcal{E})$, where $\mathcal{N}=\{1,\ldots,N\}$ denotes the set of all CAVs and $\mathcal{E}$ denotes the set of available vehicle-to-vehicle (V2V) communication links. For an ego vehicle $i$, its neighboring CAV set is defined as $\mathcal{N}_i=\{j \mid (i,j)\in\mathcal{E}\}$. Let $\mathcal{O}_i^{t}\in\mathbf{R}^{X\times Y\times Z\times C}$ denote the semantic occupancy observation of vehicle $i$ at time $t$, where $X,Y,Z$ are voxel dimensions and $C$ is the semantic channel dimension. Given current and historical observations $\{\mathcal{O}_i^{t-h}\}_{h=0}^{H}$ of length $H+1$, a scene tokenizer encodes them as compact BEV token maps $\{\mathcal{B}_i^{t-h}\}_{h=0}^{H}$, where $\mathcal{B}_i^{t}\in\mathbf{R}^{h_s\times w_s\times c_s}$ denotes a BEV token map with spatial shape $h_s\times w_s$ and channel dimension $c_s$ for feature scale $s$. Each BEV token is assigned an index and each neighboring CAV $j$ broadcasts only its token indices $\mathcal{C}_{j}^{t}$ to the ego vehicle instead of transmitting occupancy grids. We formulate collaborative latent forecasting as

\begin{equation}
\begin{split}
& \max _{\theta} \sum_{t=t_0}^{t_0+K-1} g\big(\hat{\mathcal{B}}_i^{t+1}, \mathcal{B}_i^{t+1}\big),  \\
& \text{s.t.} \quad \hat{\mathcal{B}}_i^{t+1} = \Upsilon_\theta\Big(\big\{\mathcal{B}_i^{t_0-h}\big\}_{h=0}^{H}, \sum_{j\in\mathcal{N}_i}\big\{\mathcal{C}_{j}^{t_0-h}\big\}_{h=0}^{H}\Big), \\
& \quad  \quad \sum_{j\in\mathcal{N}_i} \operatorname{cost}\big(\mathcal{C}_{j}^{t}\big) \leq \Omega,\, \forall t\in\{t_0,\ldots,t_0-H\},
\end{split}
\end{equation}
where $g(\cdot)$ measures forecast quality and $\Upsilon_\theta$ denotes the forecasting model with parameters $\theta$. The function $\operatorname{cost}(\cdot)$ measures the communication cost of the message $\mathcal{C}_{j}^{t}$ transmitted by the neighboring CAV $j$ at time $t$, and $\Omega$ denotes the aggregate communication budget per timestamp across all neighboring CAVs. Starting from $t_0$, the forecasting model autoregressively predicts future BEV token maps $\{\hat{\mathcal{B}}_i^{t_0+k}\}_{k=1}^{K}$ of length $K$, which are decoded into semantic occupancy grids $\{\hat{\mathcal{O}}_i^{t_0+k}\}_{k=1}^{K}$ by a pretrained occupancy head.

\subsection{Overall Pipeline}
\ours\ consists of CoTokenizer and CoFormer (Fig.~\ref{fig:overall_pipeline}). CoTokenizer represents occupancy observations as compact discrete BEV token maps, while CoFormer comprises a Cross-Agent Context Encoder and a Spatio-Temporal Propagation Decoder. The ego vehicle reconstructs neighboring CAVs' current BEV token maps $\{\overline{\mathcal{C}}_{j}^t \mid j \in \mathcal{N}_i\}$ from the received token indices $\{\mathcal{C}_{j}^t \mid j \in \mathcal{N}_i\}$.

\begin{figure}[t]
\centering
\includegraphics[width=0.95\linewidth]{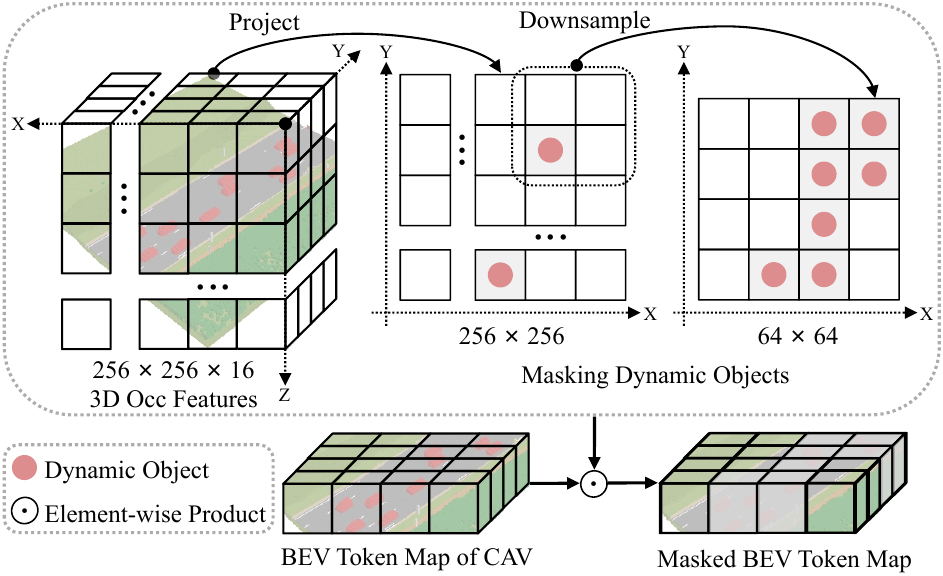}
\caption{Illustration of Dynamic Context Masking. A dynamic-object mask is generated from each neighboring CAV's original 3D occupancy grid by identifying BEV cells whose vertical voxel columns contain dynamic classes. }
\label{fig:mask_dynamic}
\end{figure}

\subsection{CoTokenizer}
Built on a VAE-style pipeline~\cite{van2017neural}, CoTokenizer provides a compact occupancy interface for collaborative forecasting. It compresses vehicle $i$'s dense semantic occupancy grid $\mathcal{O}_{i}^{t}\in\mathbf{R}^{X\times Y\times Z\times C}$ at time $t$ into a compact discrete BEV token map:
\begin{equation}
  \mathcal{B}_{i}^{t} = \mathbf{\Psi}_{\mathrm{tok}}(\mathcal{O}_{i}^{t}),
\end{equation}
where $\mathbf{\Psi}_{\mathrm{tok}}(\cdot)$ denotes the function implemented by CoTokenizer and $\mathcal{B}_{i}^{t}\in\mathbf{R}^{h_s\times w_s\times c_s}$ denotes the BEV token map. CoTokenizer follows three stages (Fig.~\ref{fig:overall_pipeline}). First, it embeds semantic labels, folds the vertical dimension into BEV channels, and progressively downsamples the resulting features with a lightweight 2D residual encoder and self-attention at the token resolution. Next, vector quantization maps each latent cell to its nearest entry in a shared $N_c$-entry codebook. Finally, a symmetric decoder (Occ Head) reconstructs the occupancy grid. Once trained, CoTokenizer is shared across all CAVs, allowing neighboring CAVs to transmit only 9-bit token indices $\mathcal{C}_{i}^{t}$ for collaborative forecasting.

\subsection{Cross-Agent Context Encoder}
The CAC Encoder builds a current-frame ego-centric collaborative representation from the ego vehicle and neighboring CAVs (Fig.~\ref{fig:overall_pipeline}). It consists of Dynamic Context Masking (DCM), Multi-Scale Cross-Agent Attention (MSCAA), and Cross-Action Attention, where the first two modules filter unreliable neighboring content and aggregate pose-aligned cross-agent spatial context. Cross-Action Attention further produces scene-aware action features consistent with the ego vehicle’s motion planning.

\textbf{Dynamic Context Masking.} DCM suppresses dynamic-object regions in neighboring CAVs' current-frame BEV token maps, allowing the CAC Encoder to focus on stable spatial context (Fig.~\ref{fig:mask_dynamic}). From CAV $j$'s occupancy grid $\mathcal{O}_{j}^{t}$, we construct a binary mask $\mathbf{D}_{j}^{t}\in\{0,1\}^{h_s\times w_s}$ by marking BEV cells whose vertical voxel columns contain dynamic classes and max-pooling to the token resolution. We then filter the token map as
\begin{equation}
\overline{\mathcal{C}}_{j,\mathrm{mask}}^{t}
=
\overline{\mathcal{C}}_{j}^{t}\odot(1-\mathbf{D}_{j}^{t}),
\end{equation}
where $\odot$ denotes element-wise multiplication with channel-wise broadcasting. This retains road layout and static obstacles while removing unreliable dynamic context. DCM applies only to current-frame encoding; the STP Decoder uses unmasked historical BEV token maps for scene evolution.

\begin{figure}[t]
\centering
\includegraphics[width=0.95\linewidth]{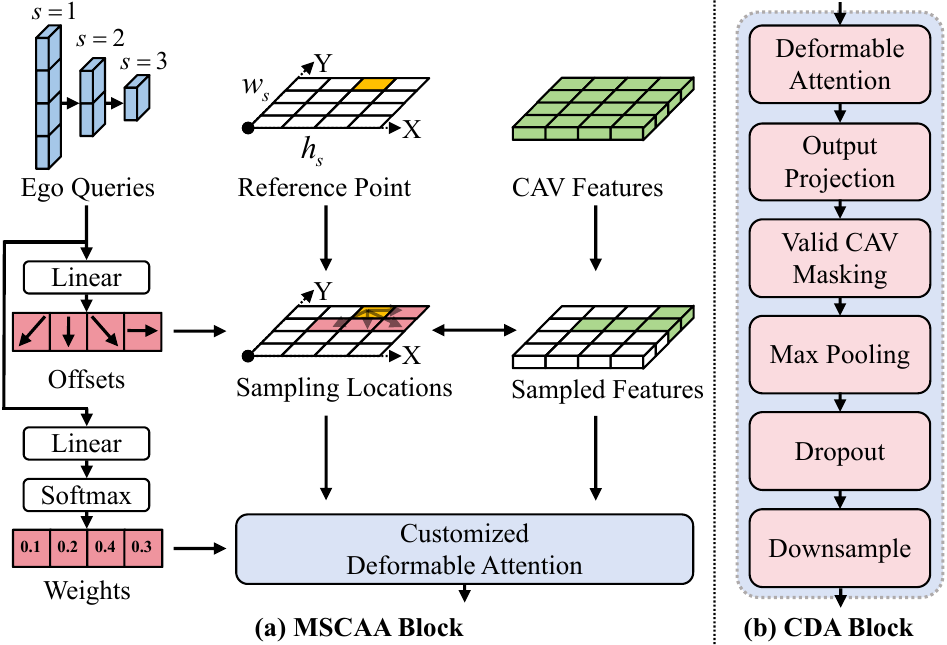}
\caption{Illustration of Multi-Scale Cross-Agent Attention. Sampling locations are generated at each scale $s$ so that ego queries can sample valid regions from neighboring CAV features. CDA denotes customized deformable attention. }
\label{fig:multi_scale_caa}
\end{figure}

\begin{table*}[t]
\centering
\setlength{\tabcolsep}{3pt}
\begin{small}
\begin{tabular}{l|l|cc|*{5}{c}|*{5}{c}}
\toprule
\multirow{2}{*}{\textbf{Dataset}}
& \multirow{2}{*}{\textbf{Method}}
& \multirow{2}{*}{\textbf{Co.}}
& \multirow{2}{*}{\textbf{Ego traj.}}
& \multicolumn{5}{c|}{\textbf{mIoU (\%) $\uparrow$}}
& \multicolumn{5}{c}{\textbf{IoU (\%) $\uparrow$}} \\
& & & &
\textbf{Rec.} & \textbf{1\,s} & \textbf{2\,s} & \textbf{3\,s} & \textbf{Avg.} &
\textbf{Rec.} & \textbf{1\,s} & \textbf{2\,s} & \textbf{3\,s} & \textbf{Avg.} \\
\midrule
\multirow{7}{*}{Co3SOP}
& OccWorld~\cite{zheng2024occworld} & \xmark & Pred. & 64.71 & 34.60 & 27.83 & 24.96 & 29.13 & 89.16 & \textbf{74.05} & \textbf{68.21} & \textbf{65.13} & \textbf{69.13} \\
& UniScene~\cite{li2025uniscene}  & \xmark & Pred. & 17.77 & 16.62 & 15.33 & 14.07 & 15.34 & 57.03 & 56.28 & 55.09 & 53.98 & 55.12 \\
& \textbf{\ours\ (Ours)} & \cmark & Pred. & \textbf{71.30} & \textbf{40.56} & \textbf{33.24} & \textbf{28.75} & \textbf{34.18} & \textbf{90.00} & \underline{72.93} & \underline{67.59} & \underline{64.73} & \underline{68.42} \\
\cmidrule(l){2-14}
& GenieDrive~\cite{yang2026geniedrive}  & \xmark & GT & 50.38 & 45.89 & 40.07 & 35.17 & 40.37 & 72.57 & 70.63 & 65.45 & 61.33 & 65.80 \\
& $I^2$-World~\cite{liao2025i2}  & \xmark & GT & 71.30 & 54.34 & 49.02 & 45.41 & 49.59 & 90.00 & 78.80 & 74.54 & 71.97 & 75.10 \\
& Future-aligned MLP fusion$^{\S}$ & \cmark & GT & 71.30 & 57.29 & 51.71 & 47.67 & 52.22 & 90.00 & \textbf{80.39} & 76.67 & 74.35 & 77.13 \\
& \textbf{\ours\ (Ours)} & \cmark & GT & \textbf{71.30} & \textbf{58.78} & \textbf{53.74} & \textbf{49.89} & \textbf{54.14} & \textbf{90.00} & \underline{80.35} & \textbf{76.71} & \textbf{74.43} & \textbf{77.16} \\
\midrule
\multirow{4}{*}{CoHFF}
& GenieDrive~\cite{yang2026geniedrive}  & \xmark & GT & 43.59 & 33.13 & 28.61 & 24.77 & 28.84 & 63.75 & 53.94 & 50.49 & 48.31 & 50.91 \\
& $I^2$-World~\cite{liao2025i2} & \xmark & GT & 74.82 & 42.31 & 35.99 & 31.92 & 36.74 & 89.95 & 66.88 & 62.98 & 60.54 & 63.46 \\
& Future-aligned MLP fusion$^{\S}$ & \cmark & GT & 74.82 & \textbf{47.06} & 40.42 & 35.45 & 40.98 & 89.95 & 68.61 & 64.22 & 61.15 & 64.66 \\
& \textbf{\ours\ (Ours)} & \cmark & GT & \textbf{74.82} & \underline{47.02} & \textbf{40.70} & \textbf{36.30} & \textbf{41.34} & \textbf{89.95} & \textbf{69.15} & \textbf{65.19} & \textbf{62.44} & \textbf{65.59} \\
\bottomrule
\end{tabular}
\end{small}
\caption{Main results grouped by dataset and future ego-trajectory access at inference (Pred. for predicted, GT for ground truth). Co. indicates access to neighboring CAV observations. Rec. measures current-frame reconstruction, and Avg. is the mean score at 1, 2, and 3 seconds. The symbol \S{} marks the future-aligned MLP baseline adapted from \ours{}.
Within each block, bold indicates a column maximum, and underlining indicates a second-place score for \ours{}.}
\label{tab:main_results}
\end{table*}

\textbf{Multi-Scale Cross-Agent Attention.} MSCAA aggregates pose-aligned spatial context from neighboring CAVs at multiple feature scales (Fig.~\ref{fig:multi_scale_caa}). The relative pose $\mathbf{T}_{j \rightarrow i}^{t}\in\mathbf{R}^{4\times4}$ is inverted and converted to a normalized BEV affine transform $\mathbf{\Theta}_{i \rightarrow j}^{t}$. At each scale $s$, it generates reference points in neighboring CAV $j$'s frame:
\begin{equation}
\mathbf{r}_{i \rightarrow j}^{t,s} = \Gamma(\mathbf{\Theta}_{i \rightarrow j}^{t}; h_s, w_s) \in [0,1]^{h_s \times w_s \times 2},
\end{equation}
where $\Gamma(\cdot)$ denotes normalized affine-grid generation for a feature map of spatial shape $h_s\times w_s$. Centered on these pose-aligned reference points, the customized deformable attention enables ego queries $\mathbf{Q}_{i}^{t,s}$ to sample a sparse local neighborhood from each neighboring CAV's features $\mathbf{V}_{j}^{t,s}$:

\begin{equation}
\check{\mathcal{B}}_{j \rightarrow i}^{t,s} = \mathrm{DeformAttn}\left(\mathbf{Q}_{i}^{t,s}, \mathbf{r}_{i \rightarrow j}^{t,s}, \mathbf{V}_{j}^{t,s}\right).
\end{equation}
The resulting responses are combined across neighboring CAVs by validity-aware max pooling:
\begin{equation}
\widetilde{\mathcal{B}}_{i}^{t,s} = \max_{j \in \mathcal{N}_i} \left( \mathbf{v}_{j}^{t} \cdot \check{\mathcal{B}}_{j \rightarrow i}^{t,s} \right),
\end{equation}
where $\cdot$ uses a mask $\mathbf{v}_{j}^{t}$ to exclude unavailable neighbors from the maximum. Thus, MSCAA retrieves complementary evidence through sparse, pose-aware sampling while remaining robust to partial overlap, unavailable neighboring CAVs, moderate pose errors and scale changes.

Building on the aggregated collaborative scene representation, Cross-Action Attention conditions ego-motion queries on this context through multi-head cross-attention followed by a residual MLP, yielding scene-aware action features aligned with the ego vehicle’s motion planning.

\subsection{Spatio-Temporal Propagation Decoder}
After current-frame spatial context is encoded, the STP Decoder propagates the latent scene to future frames through Collaborative Transformation, Spatio-Temporal Cross-Agent Fusion (STCAF), and Temporal Fusion. The first two modules align current and historical neighboring latent observations to the target future ego frame as \emph{virtual neighbors}, extract spatially queryable temporal evidence, and fuse it with ego history through the Temporal Fusion module.

\textbf{Collaborative Transformation.} As shown in Fig.~\ref{fig:overall_pipeline}, a lightweight Action Head maps scene-aware action features from the CAC Encoder to the current-to-future ego transformation $\mathbf{T}_{i}^{t_0\rightarrow t_0+1}$. For each neighboring CAV $j$ at time $t_0-h$, where $h\in\{0,\ldots,H\}$, we align its BEV token map $\overline{\mathcal{C}}_{j}^{t_0-h}$ with the future ego frame by composing
\begin{equation}
\mathbf{T}_{j\rightarrow i}^{t_0-h \rightarrow t_0+1}
=
\mathbf{T}_{i}^{t_0 \rightarrow t_0+1} \cdot
\mathbf{T}_{j\rightarrow i}^{t_0-h \rightarrow t_0}.
\end{equation}
The resulting transform generates future-frame reference points for deformable attention in STCAF.

\textbf{Spatio-Temporal Cross-Agent Fusion.} We flatten neighboring CAV and temporal dimensions into $|\mathcal{N}_i|\times (H+1)$ virtual neighbors denoted by $\mathcal{V}_{r}$,
\begin{equation}
\left\{
\overline{\mathcal{C}}_{j}^{t-h}
\right\}_{\substack{j=1,\ldots,|\mathcal{N}_i|\\h=0,\ldots,H}}
\xrightarrow{\mathrm{flatten}}
\left\{
\mathcal{V}_{r}
\right\}_{r=1}^{|\mathcal{N}_i| \times (H+1)}.
\end{equation}
Each virtual neighbor keeps its own reference points for future frame prediction, so different timestamps from the same neighboring CAV can contribute distinct evidence. The STP Decoder alternates STCAF with ego-history fusion, which is implemented through a lightweight MLP-based Temporal Fusion module, yielding
\begin{equation}
\hat{\mathcal{B}}_{i}^{t_0+1}
=
\Phi_{\mathrm{dec}}
\left(
\widetilde{\mathcal{B}}_{i}^{t_0},
\{\mathcal{B}_{i}^{t_0-h}\}_{h=0}^{H},
\{\mathcal{V}_{r}\}_{r=1}^{|\mathcal{N}_i| \times (H+1)}
\right),
\end{equation}
where $\widetilde{\mathcal{B}}_{i}^{t_0}$ denotes the refined BEV token map at current time $t=t_0$ after the CAC Encoder, and $\Phi_{\mathrm{dec}}(\cdot)$ denotes the function implemented by the STP Decoder. This mechanism propagates future BEV token maps from both neighboring CAVs' and ego's temporal memory, which are subsequently decoded into future occupancy grids by the Occ Head, rather than relying only on current collaborative completion.

\begin{figure*}[t]
    \centerline{\includegraphics[width=\linewidth]{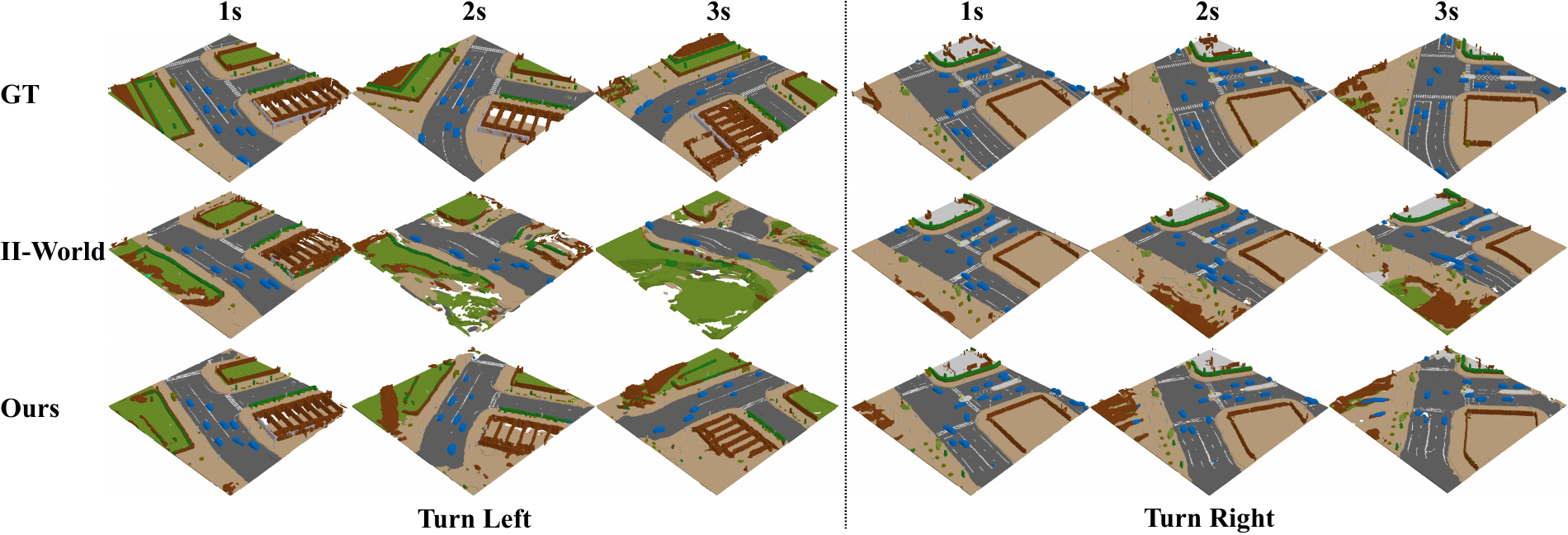}}
	 \caption{Qualitative comparison in turning scenarios at forecast horizons of 1–3\,s. \ours\ maintains more accurate road structure and dynamic-object occupancy than $I^2$-World in both left-turn and right-turn cases. }
	 \label{fig:vis_turn}
\end{figure*}

\subsection{Loss Functions}
Following the two-stage training scheme, we first train CoTokenizer using semantic occupancy reconstruction and vector quantization losses. We then freeze CoTokenizer and train CoFormer to predict future BEV token maps.
\begin{equation}
\begin{aligned}
\mathcal{L}_{\mathrm{ct}} &= \mathcal{L}_{\mathrm{rec}} + \lambda_{\mathrm{vq}}\mathcal{L}_{\mathrm{vq}}, \\
\mathcal{L}_{\mathrm{cf}} &= \sum_{k=1}^{K} \alpha_k \left\|\hat{\mathcal{B}}_{i}^{t+k}-\mathcal{B}_{i}^{t+k}\right\|_2^2 + \lambda_{\mathrm{ctraj}}\mathcal{L}_{\mathrm{ctraj}} + \mathcal{L}_{\mathrm{crot}}.
\end{aligned}
\end{equation}
Here, $\mathcal{L}_{\mathrm{rec}}$ combines the class-weighted focal loss~\cite{lin2017focal} and the Lov\'asz-Softmax loss~\cite{berman2018lovasz}, and $\mathcal{L}_{\mathrm{vq}}$ is the standard vector-quantization loss~\cite{van2017neural}. At forecasting horizon $k$, $\hat{\mathcal{B}}_{i}^{t+k}$ and $\mathcal{B}_{i}^{t+k}$ denote the predicted and ground-truth BEV token maps, respectively; $\alpha_k$ balances the losses across horizons; and $\left\|\cdot\right\|_2^2$ denotes the squared Euclidean norm. The auxiliary losses $\mathcal{L}_{\mathrm{ctraj}}$ weighted by $\lambda_{\mathrm{ctraj}}$ and $\mathcal{L}_{\mathrm{crot}}$ supervise future ego translation and rotation, respectively.

\section{Experiments}
\subsection{Experimental Setup}
\textbf{Datasets and Metrics.}
We evaluate \ours{} on Co3SOP~\cite{wu2025synthetic} and CoHFF~\cite{song2024collaborative}, two collaborative occupancy forecasting datasets derived from OPV2V~\cite{xu2022opv2v}. In both datasets, each ego-centric occupancy grid spans $76.8\times76.8\times4.8\,\mathrm{m}^3$ and is discretized into $256\times256\times16$ voxels at a resolution of $0.3\times0.3\times0.3\,\mathrm{m}^3$. Following prior occupancy world models~\cite{zheng2024occworld,gu2024dome,liao2025i2,shi2026come}, we use a forecasting interval of 0.5\,s and report results at 1, 2, and 3\,s, as well as their average. We evaluate class-wise semantic forecasting using semantic mIoU, averaged over 19 semantic classes (excluding the empty class and four classes absent from the validation split), and class-agnostic occupied/free prediction using binary IoU.

\textbf{Implementation Details.}
CoTokenizer employs a 512-entry codebook shared across CAVs and produces $64\times64$ BEV token maps with 128 channels. CoFormer takes four historical frames and the current frame as input to predict six future frames. At each time step, the ego vehicle communicates with at most two neighboring CAVs within a range of 38.4\,m. We use the original OPV2V train/validation split, training for 50 epochs with a total batch size of 64 on four NVIDIA H100 GPUs and evaluating on the validation split. We optimize the model using AdamW~\cite{loshchilov2019decoupled} with an initial learning rate of $1\times10^{-3}$ and a weight decay of $1\times10^{-2}$. \ours{} has 23.05 million parameters and achieves an inference throughput of 36.8 frames per second on a single NVIDIA H100 GPU.

\subsection{Main Results}
\begin{figure*}[t]
    \centerline{\includegraphics[width=\linewidth]{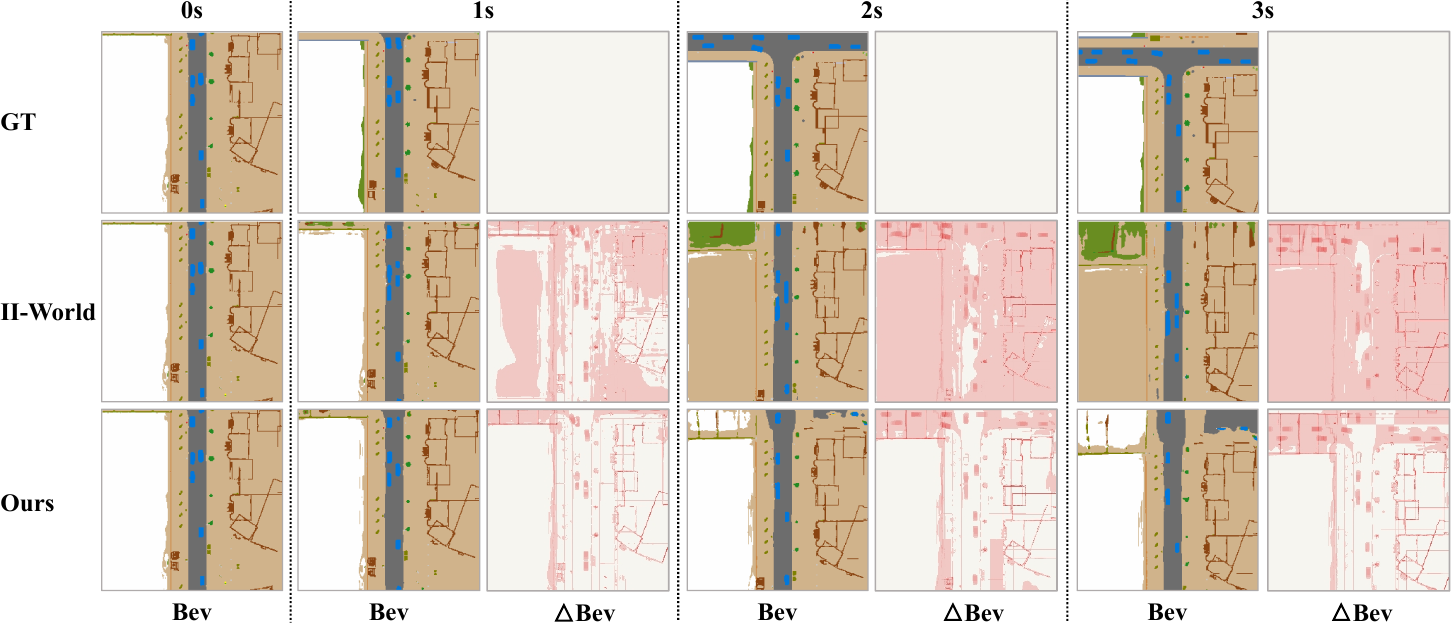}}
	 \caption{Bird's-eye-view comparison in a straight-driving scenario from 0\,s to 3\,s. The $\Delta$BEV columns show the difference between the forecast and the ground truth: red indicates inconsistent vertical voxel pillars, darker red denotes larger pillar-level errors, and light gray denotes consistency with the ground truth. }
	 \label{fig:vis_straight}
\end{figure*}

Tab.~\ref{tab:main_results} groups methods by dataset and their access to ground-truth future ego trajectories at inference. OccWorld and UniScene use predicted trajectories on Co3SOP. GenieDrive and $I^2$-World use ground-truth trajectories on both datasets. $I^2$-World shares our CoTokenizer. UniScene omits box and map inputs unavailable in OPV2V. Implementations of ZeRCP~\cite{chen2026zercp} and Multi-Agent~\cite{zhang2026multi} were unavailable at submission. Our multi-vehicle baseline, future-aligned MLP fusion, replaces only the CAC/STP cross-agent attention with valid-feature averaging and an MLP.

With predicted ego trajectories on Co3SOP, \ours{} improves average semantic mIoU by 5.05 percentage points over OccWorld (34.18\% vs.\ 29.13\%), while its average binary IoU is 0.71 points lower (68.42\% vs.\ 69.13\%). With the ground-truth ego trajectories, \ours\ achieves the best semantic mIoU and binary IoU across both datasets, with average semantic mIoU gains of 9.17\% (54.14\% vs.\ 49.59\%) on Co3SOP and 12.52\% (41.34\% vs.\ 36.74\%) on CoHFF over the state-of-the-art occupancy forecasting baseline. The improvements remain stable across forecasting horizons: compared with $I^2$-World, \ours\ improves semantic mIoU by 4.44, 4.72, and 4.48 points on Co3SOP and by 4.71, 4.71, and 4.38 points on CoHFF at 1, 2, and 3 seconds, respectively. At the challenging 3-second horizon, the corresponding relative improvements are 9.86\% on Co3SOP (49.89\% vs.\ 45.41\%) and 13.72\% on CoHFF (36.30\% vs.\ 31.92\%), demonstrating the advantage of \ours\ in long-term forecasting. The future-aligned MLP baseline also outperforms ego-only $I^2$-World in semantic mIoU and IoU on both datasets, supporting the value of neighboring CAVs' observations for forecasting.

\subsection{Ablation Studies}
\begin{table}[t]
\centering
\setlength{\tabcolsep}{3pt}
\begin{tabular}{c|ccc|cc}
\toprule
\textbf{Neighbors} & \textbf{DCM} & \textbf{MSCAA} & \textbf{STCAF} & \textbf{mIoU} & \textbf{IoU} \\
\midrule
\cmark & \xmark & \cmark & \xmark & 48.74 & 75.48 \\
\cmark & \xmark & \xmark & \cmark & 49.88 & 76.36 \\
\cmark & \xmark & \cmark & \cmark & 54.09 & \textbf{77.47} \\
\xmark & \cmark & \cmark & \cmark & 51.37 & 76.96 \\
\cmark & \cmark & \cmark & \cmark & \textbf{54.14} & 77.16 \\
\bottomrule
\end{tabular}
\caption{Neighbor inputs and key module ablation on Co3SOP with GT ego trajectories. The mIoU and IoU metrics evaluate the quality of generated future occupancy grids.}
\label{tab:module_ablation}
\end{table}

\textbf{Ablations of Neighbor Inputs and Key Modules.}
With the full architecture, adding neighbor observations raises average semantic mIoU from 51.37\% to 54.14\% (+2.77 points) and binary IoU from 76.96\% to 77.16\% (+0.20 points) on Co3SOP (Tab.~\ref{tab:module_ablation}). With DCM disabled, combining current-frame attention (MSCAA) and historical fusion (STCAF) gives 54.09\% mIoU, compared with 48.74\% for MSCAA alone and 49.88\% for STCAF alone. Adding DCM changes mIoU by +0.05 points and binary IoU by -0.31 points.

\begin{figure}[t]
\centering
\includegraphics[width=0.95\linewidth]{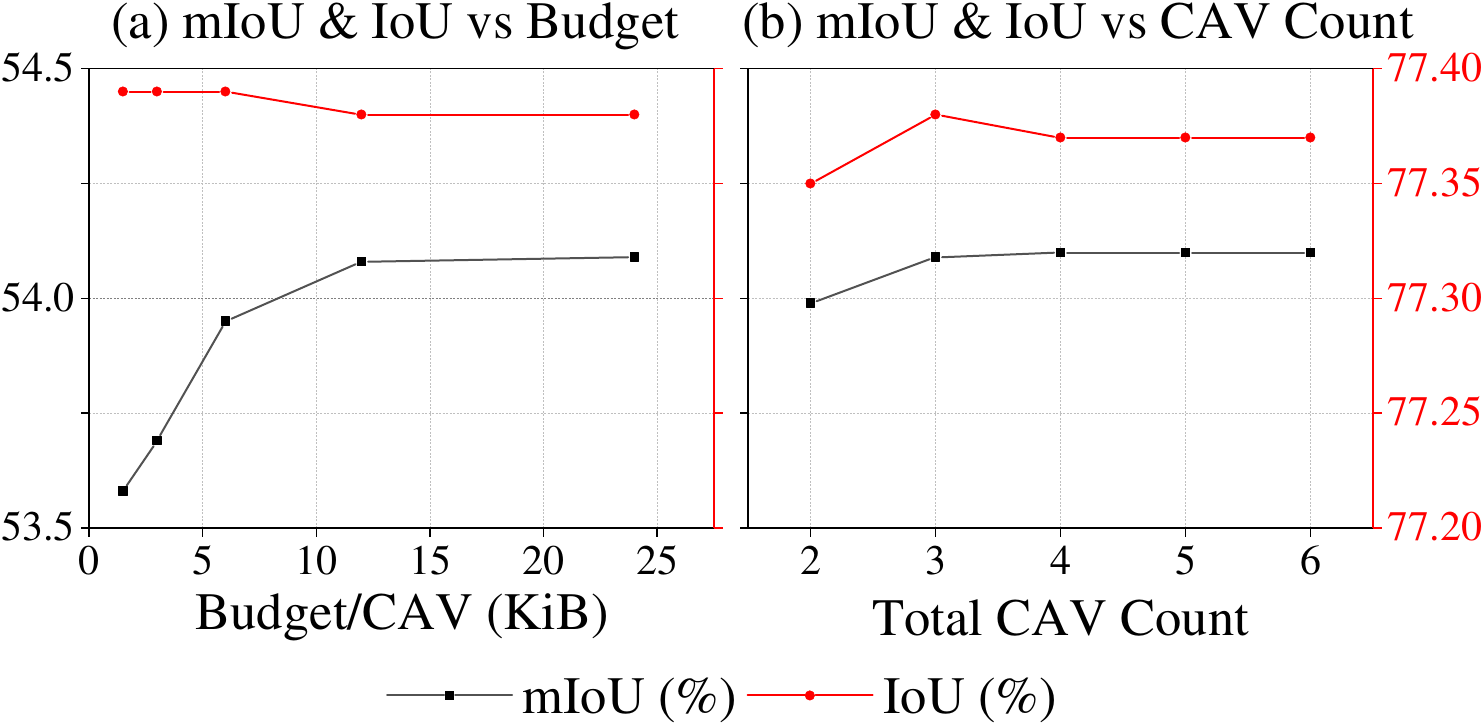}
\caption{Ablation studies on the per-CAV communication budget and
the total CAV count. }
\label{fig:com_tradeoff}
\end{figure}

\begin{figure}[t]
\centering
\includegraphics[width=0.95\linewidth]{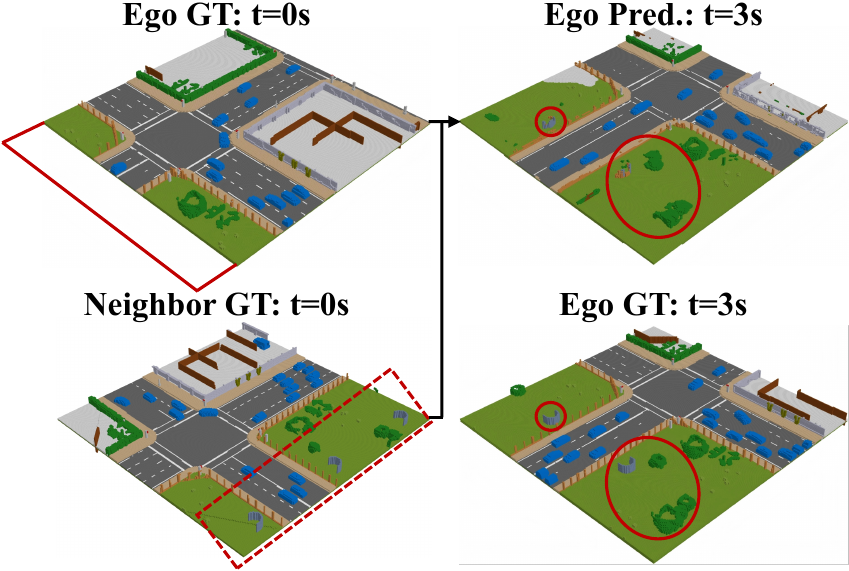}
\caption{A neighboring CAV helps the ego vehicle forecast occupancy beyond its current grid. }
\label{fig:comple_view}
\end{figure}

\textbf{Ablations of Collaborative Communication.}
We vary the inputs to a fixed checkpoint trained with two synchronized neighbors (Fig.~\ref{fig:com_tradeoff}). With history cached, each new frame contains $16^2+32^2+64^2+4\times64^2$ nine-bit indices (23.91~KiB packed). The four residual maps reconstruct the same frame. A separately packed $64^2$-bit dynamic mask would add 0.50~KiB, giving 24.41~KiB of content per neighbor, compared with 640~KiB for a dense $256\times256\times16$ grid of five-bit labels. The resulting $26.2\times$ size ratio excludes pose metadata, packet headers, and other protocol overhead. Reducing the per-neighbor index budget from 24 to 1.5~KiB lowers semantic mIoU by only 0.51 percentage points. At full budget, increasing the total CAV count from two to six raises it by just 0.11 points. Binary IoU stays near 77.4\% in both panels, suggesting that class-agnostic occupancy accuracy may already have saturated under these conditions. Both metrics indicate that forecasting is robust across the tested budgets and CAV counts. Ego trajectory access has a larger effect on the forecasting performance, with average semantic mIoU on Co3SOP falling from 54.14\% with the ground-truth trajectories to 34.18\% with predicted trajectories (Tab.~\ref{tab:main_results}).

\subsection{Visualization}
Fig.~\ref{fig:vis_turn} and Fig.~\ref{fig:vis_straight} compare \ours\ with $I^2$-World on Co3SOP. In turning scenarios, \ours\ better preserves road topology and vehicle layout after the ego vehicle changes heading, while $I^2$-World misses context outside the ego history. In straight-driving scenes, \ours\ better preserves lane structure, dynamic-object occupancy, and distant static context over longer horizons. The $\Delta$BEV columns in Fig.~\ref{fig:vis_straight} show less pillar-level disagreement with ground truth for \ours{} than for $I^2$-World. As shown in Fig.~\ref{fig:comple_view}, the neighbor observes a road segment outside the ego grid at 0\,s. This complementary view helps the ego vehicle forecast a more complete scene at 3\,s.

\section{Conclusion}
We presented \ours, a collaborative occupancy world model for dynamic 4D scene forecasting. CoTokenizer enables efficient communication between vehicles through token indices. CoFormer integrates DCM and MSCAA to construct aligned collaborative context and employs STCAF to transform historical latent representations from neighboring CAVs into future-aligned virtual-neighbor features. Experiments on Co3SOP and CoHFF demonstrate consistent improvements over evaluated baselines, highlighting the value of cross-agent context for future scene modeling.

\section*{Acknowledgments}
This work was supported in part by Shenzhen Science and Technology Major Project under Grant KJZD20240903102000001; in part by the Science and Technology Planning Project of Key Laboratory of Advanced IntelliSense Technology, Guangdong Science and Technology Department, under Grant 2023B1212060024;
in part by the Guangdong Provincial Key Laboratory of Sea-Air-Space Communication, China; in part by the National Natural Science Foundation of China under Grant W2611084; in part by the Guangdong International Science and Technology Cooperation Program under Grant 2025A0505020024; in part by the Key-Area Research and Development Program of Guangdong Province under Grant 2026B0909060001; and in part by the Shenzhen Loop Area Institute under Grant SPF10120250004.

\bibliography{aaai2027}

\clearpage
\section*{Supplementary Material}
\appendix
\setcounter{secnumdepth}{1}
\section{Forecasting Protocol}
\label{sec:supp_data}

\textbf{Occupancy grids.} Co3SOP~\cite{wu2025synthetic} and CoHFF~\cite{song2024collaborative} use synchronized vehicle poses from OPV2V~\cite{xu2022opv2v}. We use the largest Co3SOP grid. For CoHFF, we transform all available synchronized semantic LiDAR point clouds into each ego vehicle's frame and assign each nonempty voxel its majority label. Both datasets use $256\times256\times16$ grids with 0.3\,m voxels. Each has 21,139 training frames and 10,478 validation frames before filtering by horizon.

\textbf{Temporal sampling.} For each vehicle, we take the current frame and four past frames at five-frame intervals (0.5\,s at 10\,Hz). We pad short histories with the earliest observation. We evaluate each of the six future grids in its own ego frame, excluding targets beyond the sequence boundary.

\textbf{Motion conditioning.} Let $\mathbf{p}_k=(x_k,y_k)$ be the ego position $0.5k$ seconds after the forecast origin, expressed in the initial LiDAR frame with $x$ forward and $y$ to the right. The trajectory target is $\mathbf{p}_k-\mathbf{p}_{k-1}$. The one-hot maneuver command encodes right ($y_6-y_0\geq 2$\,m), left ($y_6-y_0\leq-2$\,m), or straight otherwise. If step 6 is unavailable, we use the last sampled position.

We estimate initial planar velocity and yaw rate from poses 0.5\,s apart, using a forward difference when available and a backward difference otherwise. Velocity is expressed in the source vehicle frame. At each rollout step, the motion embedding and neighbor alignment use either the annotated ego transform (GT) or the Action Head prediction (Pred.). Both settings feed predicted ego states and scene features into the next step.

\section{Evaluation Metrics}
\label{sec:supp_metrics}

At each forecast horizon (1, 2, and 3\,s), we pool voxel counts
over all samples with a valid target at that horizon, even if
later targets are unavailable. For predicted and ground-truth voxel sets $P$ and $G$, we compute $J(P,G)=|P\cap G|/|P\cup G|$. Semantic mIoU averages $J$ over 19 classes in the validation split, excluding the empty class and four additional semantic classes (pedestrians, sky, rail track, and water). Binary IoU applies $J$ to all occupied voxels regardless of class. We report the arithmetic mean of the scores
at the three forecast horizons and evaluate current-frame
reconstruction separately.

\section{Implementation Details}
\label{sec:supp_implementation}

\textbf{CoTokenizer.} We embed each voxel label in 16 dimensions and fold the 16 vertical slices into BEV channels. A residual encoder with channel multipliers $(1,2,4)$ produces a $64\times64\times128$ feature map. Vector quantization uses a shared codebook of 512 vectors of dimension 128~\cite{van2017neural}. We apply random flips along both BEV axes and use the epoch-20 checkpoint on Co3SOP and the epoch-36 checkpoint on CoHFF.

\textbf{CoFormer.} We freeze CoTokenizer and precompute the BEV features. The CAC Encoder and STP Decoder each have three layers of width 128 with eight cross-agent attention heads. We use scheduled sampling~\cite{bengio2015scheduled} and compute the squared forecast error on continuous feature vectors. We report results for the EMA checkpoint with the highest average semantic mIoU on the validation set on each dataset, corresponding to epoch 50 on Co3SOP and epoch 30 on CoHFF.

\textbf{Optimization.} Both stages use AdamW~\cite{loshchilov2019decoupled} with weight decay $10^{-2}$, a gradient norm limit of 5, and 200 linear warm-up iterations. The learning rates are $5\times10^{-4}$ for CoTokenizer and $10^{-3}$ for CoFormer.

\section{Robustness on Co3SOP}
\label{sec:supp_results}

With GT ego transforms and up to two synchronized neighbors, precomputed neighbor features give 54.14\% mIoU and 77.16\% IoU in the main evaluation. Reconstructing these features from indices with the same checkpoint gives 54.09\% and 77.38\%, our reference for the tests below. We use the 38.4\,m neighbor range throughout and vary one condition at a time unless indicated. We fix the seeds for pose noise and packet loss.

\subsection{Communication and Localization}
\label{sec:supp_comm}

\textbf{Index budgets.} With history cached, $n$ indices cost $9n/8192$\,KiB per new frame. A full frame contains 21,760 indices (23.91\,KiB). We do not transmit a dynamic mask in these tests. The budget also excludes poses and protocol overhead. We retain spatial indices from coarse to fine, followed by the four residual maps for that frame. Missing indices contribute zero vectors at lookup. A 1.5\,KiB cap retains 1,365 indices covering the $16^2$ and $32^2$ maps and the first 85 entries of the $64^2$ map.

\begin{table}[t]
\centering
\setlength{\tabcolsep}{2.5pt}
\begin{small}
\begin{tabular}{ccc|ccc}
\toprule
\multicolumn{3}{c|}{\textbf{Aggregate budget}} & \multicolumn{3}{c}{\textbf{Link bandwidth}} \\
\textbf{KiB} & \textbf{mIoU(\%)$\uparrow$} & \textbf{IoU(\%)$\uparrow$} & \textbf{KiB/s} & \textbf{mIoU(\%)$\uparrow$} & \textbf{IoU(\%)$\uparrow$} \\
\midrule
12 & 53.69 & 77.38 & 11  & 54.01 & 77.37 \\
24 & 53.96 & 77.38 & 21  & 54.06 & 77.37 \\
48 & 54.09 & 77.38 & 37  & 54.07 & 77.36 \\
96 & 54.10 & 77.37 & 122 & 54.08 & 77.37 \\
\bottomrule
\end{tabular}
\end{small}
\caption{Independent sweeps of the aggregate index budget per timestamp (left) and bandwidth per neighbor (right).}
\label{tab:supp_communication}
\end{table}

\begin{figure*}[t]
\centering
\includegraphics[width=0.93\linewidth]{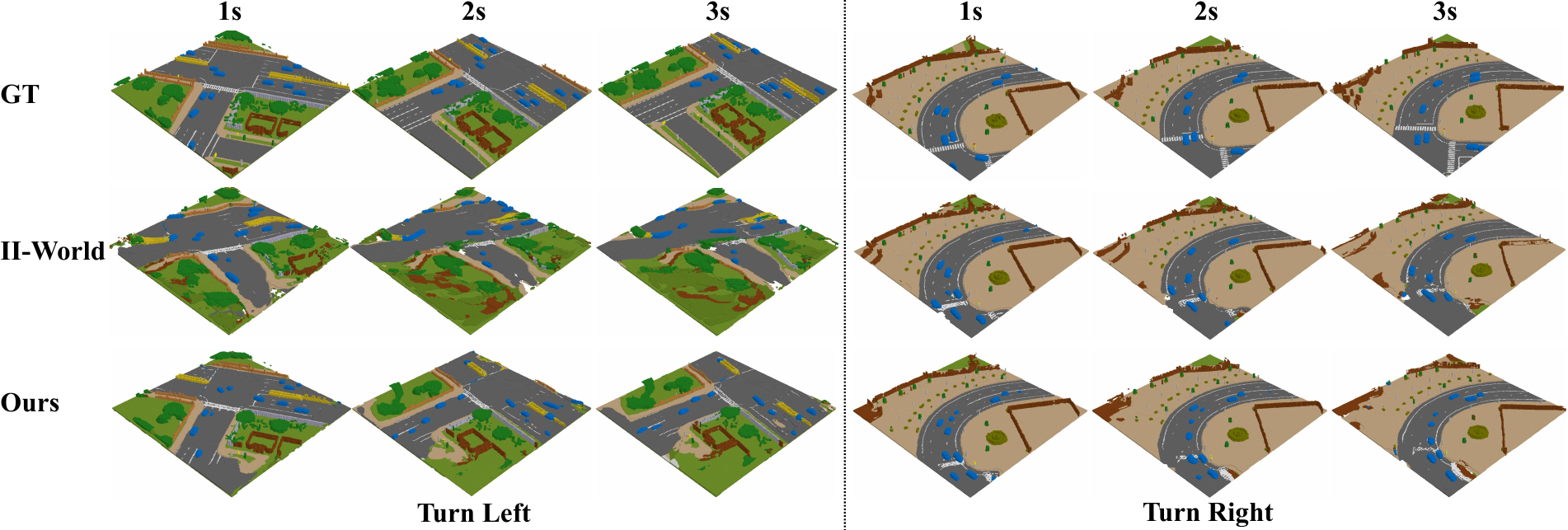}
\caption{Left and right turns on Co3SOP at 1, 2, and 3\,s. GT denotes ground truth.}
\label{fig:vis_turn_sup}
\end{figure*}

\textbf{Aggregate budget and bandwidth.} Each of up to four neighbors gets one quarter of the budget. Unused shares remain unassigned. Raising the budget from 12 to 48\,KiB improves mIoU by 0.40 points. Doubling it to 96\,KiB adds 0.01 points (Tab.~\ref{tab:supp_communication}).

The bandwidth sweep uses up to two neighbors. We divide the index payload by the link rate, add a uniform random delay of 0--100\,ms and a fixed processing delay of 30\,ms, then round up to 0.5\,s intervals. The five-frame window caps the effective delay at 2\,s. Across the tested rates, mIoU varies by 0.07 points.

\begin{table}[t]
\centering
\setlength{\tabcolsep}{2.5pt}
\small
\begin{tabular}{ccc|ccc}
\toprule
\multicolumn{3}{c|}{\textbf{Position noise}} & \multicolumn{3}{c}{\textbf{Heading noise}} \\
\textbf{$\sigma$ (m)} & \textbf{mIoU(\%)$\uparrow$} & \textbf{IoU(\%)$\uparrow$} & \textbf{$\sigma$ ($^\circ$)} & \textbf{mIoU(\%)$\uparrow$} & \textbf{IoU(\%)$\uparrow$} \\
\midrule
0.0 & 54.09 & 77.38 & 0.0 & 54.09 & 77.38 \\
0.1 & 54.08 & 77.37 & 0.2 & 54.08 & 77.37 \\
0.2 & 54.04 & 77.36 & 0.4 & 54.06 & 77.37 \\
0.3 & 53.99 & 77.35 & 0.6 & 54.02 & 77.36 \\
0.4 & 53.93 & 77.34 & 0.8 & 53.99 & 77.35 \\
0.5 & 53.87 & 77.33 & 1.0 & 53.95 & 77.34 \\
1.0 & 53.61 & 77.26 & 2.0 & 53.78 & 77.29 \\
\bottomrule
\end{tabular}
\caption{Neighbor pose noise with one standard deviation varied at a time. }
\label{tab:supp_localization_noise}
\end{table}

\textbf{Neighbor poses.} We perturb each neighbor's current and past global poses with independent zero-mean Gaussian noise before alignment. The ego pose stays fixed. Noise with a standard deviation of 1\,m per planar axis or $2^\circ$ in yaw reduces mIoU by 0.48 or 0.31 points, respectively (Tab.~\ref{tab:supp_localization_noise}).

\textbf{Delay and loss.} For fixed delays we shift each neighbor's features and poses together, repeating the earliest available frame at the window boundary. We simulate packet loss independently for each neighbor and frame, reusing the last received message and pose within the window. If none has arrived, the neighbor is unavailable. A 2\,s delay reduces mIoU by 0.08 points, while 50\% loss reduces it by 0.37 points (Tab.~\ref{tab:supp_message_impairments}). These results suggest that \ours{} is robust to delayed observations and intermittent message loss.

\begin{table}[t]
\centering
\small
\begin{tabular}{lrr}
\toprule
\textbf{Message condition} & \textbf{mIoU(\%)$\uparrow$} & \textbf{IoU(\%)$\uparrow$} \\
\midrule
No delay or loss & 54.09 & 77.38 \\
\midrule
Delay 0.5\,s & 54.08 & 77.37 \\
Delay 1.0\,s & 54.07 & 77.36 \\
Delay 2.0\,s & 54.01 & 77.37 \\
\midrule
Packet loss 10\% & 54.02 & 77.31 \\
Packet loss 30\% & 53.86 & 77.17 \\
Packet loss 50\% & 53.72 & 77.03 \\
\bottomrule
\end{tabular}
\caption{Forecast accuracy under fixed message delay or independent packet loss with up to two neighbors.}
\label{tab:supp_message_impairments}
\end{table}

\subsection{Ego Motion}

\textbf{Systematic bias.} At every 0.5\,s step we left-multiply the GT ego transform by the same rigid offset. Translation is along the output frame's $x$ axis and yaw is about its vertical axis. Both motion embedding and neighbor alignment use the perturbed transform. The effect depends on the sign of the offset (Tab.~\ref{tab:supp_ego_bias}). A $-0.2$\,m bias reduces mIoU by 19.42 points, compared with 8.53 points for $+0.2$\,m.

\begin{table}[t]
\centering
\setlength{\tabcolsep}{2.5pt}
\small
\begin{tabular}{rrrr}
\toprule
\textbf{$x$ bias (m)} & \textbf{Yaw bias ($^\circ$)} & \textbf{mIoU(\%)$\uparrow$} & \textbf{IoU(\%)$\uparrow$} \\
\midrule
0 & 0 & 54.09 & 77.38 \\
\midrule
$-0.2$ & 0 & 34.67 & 69.41 \\
$-0.5$ & 0 & 28.02 & 65.21 \\
$-1.0$ & 0 & 23.42 & 62.17 \\
$+0.2$ & 0 & 45.56 & 75.34 \\
$+0.5$ & 0 & 39.52 & 71.98 \\
$+1.0$ & 0 & 35.41 & 69.44 \\
\midrule
0 & $-0.5$ & 41.95 & 72.53 \\
0 & $-1.0$ & 36.73 & 69.68 \\
0 & $-2.0$ & 32.45 & 67.23 \\
0 & $+0.5$ & 38.07 & 70.28 \\
0 & $+1.0$ & 26.00 & 63.59 \\
0 & $+2.0$ & 18.35 & 58.65 \\
\midrule
$+0.5$ & $+1.0$ & 37.06 & 70.44 \\
\bottomrule
\end{tabular}
\caption{Persistent bias in the GT ego transform at every forecast step. Neighbor poses and messages stay fixed.}
\label{tab:supp_ego_bias}
\end{table}

\textbf{Predicted motion.} To quantify ego-motion prediction
accuracy, we evaluate the ego poses predicted by the Action
Head on Co3SOP with all six valid future targets. At forecast horizons of 1, 2, and 3\,s, the mean translation errors are 0.797, 2.281, and 4.132\,m, respectively, and the
corresponding mean yaw errors are $1.308^\circ$,
$2.581^\circ$, and $4.006^\circ$. Both errors increase
with the forecasting horizon, highlighting the challenge
of long-term ego-motion prediction.

\section{Additional Qualitative Results}
\label{sec:supp_visualization}

\begin{figure*}[t]
\centering
\includegraphics[width=\linewidth]{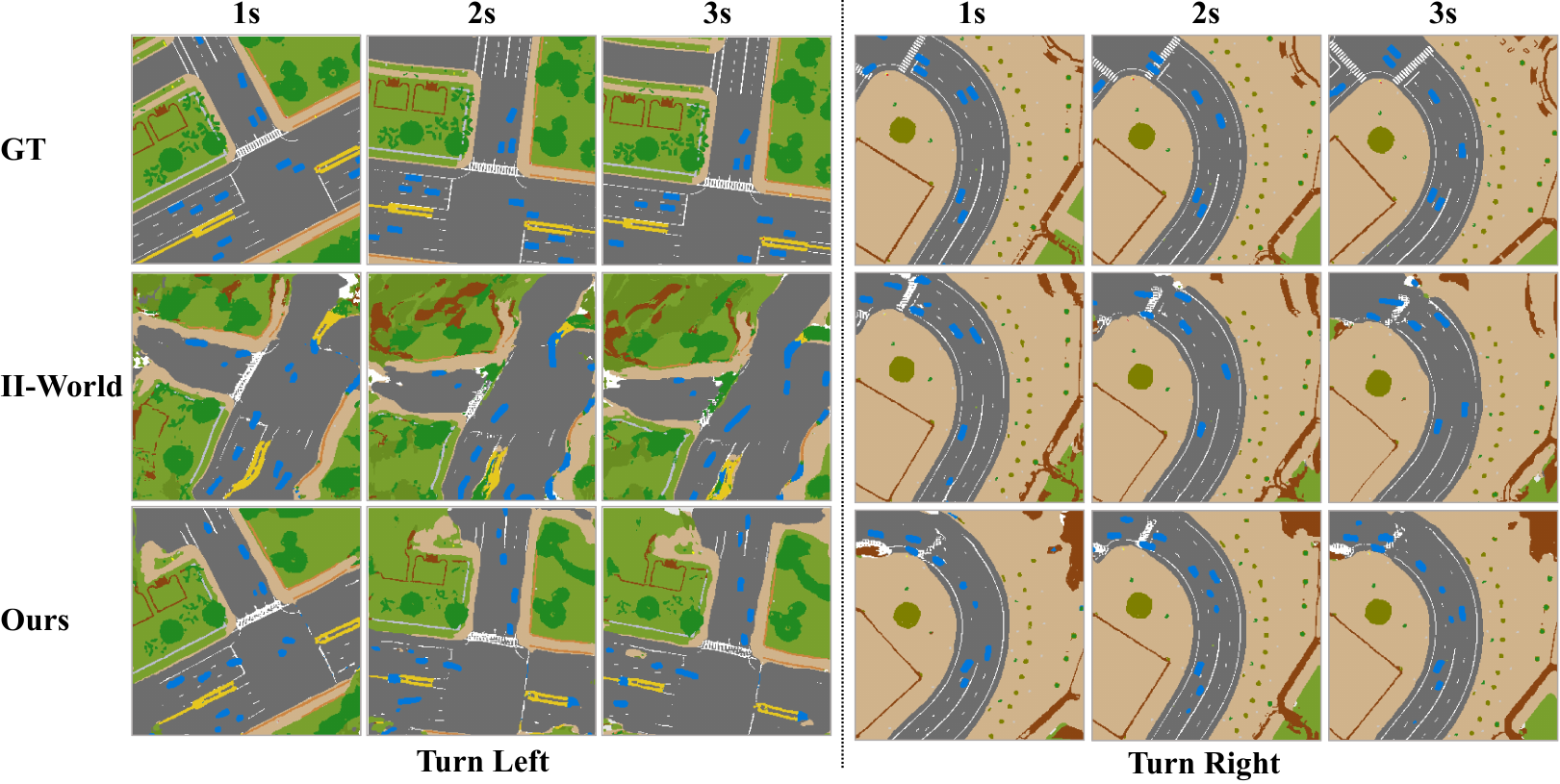}
\caption{BEV projections of the turns in Fig.~\ref{fig:vis_turn_sup}, with matching rows and forecast horizons.}
\label{fig:vis_turn_bev_sup}
\end{figure*}

\begin{figure*}[t]
\centering
\includegraphics[width=\linewidth]{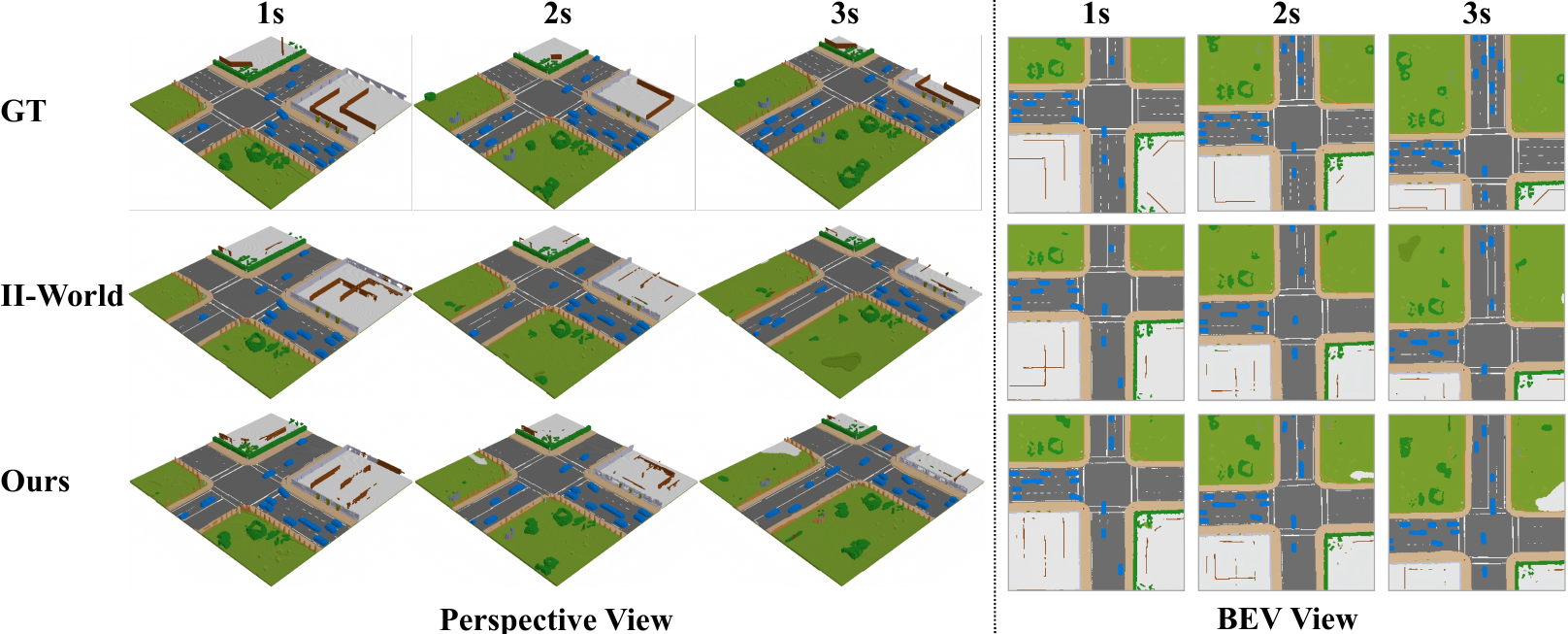}
\caption{Straight driving on Co3SOP at 1, 2, and 3\,s in perspective (left) and BEV (right).}
\label{fig:vis_straight_sup}
\end{figure*}

Figures~\ref{fig:vis_turn_sup} and~\ref{fig:vis_turn_bev_sup} show the same two turns from different viewpoints. In the left turn at 3\,s, \ours{} preserves the shape of the traffic island more closely than $I^2$-World. Fig.~\ref{fig:vis_straight_sup} shows a straight approach to an intersection.

\end{document}